# Ultrasound-driven Mechanical Transmission for Machines and Robots

Zhiyuan Zhang[1,2]†, Mahmoud Medany[1,2]†, Adrian Paskert[3,4], Nando Geiger[2], Justus Schnermann[3,4], Taha Omar[2], Robinson Cortes-Huerto[3,4], Raphael Wittkowski[3,4], Daniel Ahmed[1,2]*

**Affiliations:**

[1]Acoustic Robotics Systems Lab, ARTORG Center for Biomedical Engineering Research, Faculty of Medicine, University of Bern, 3008 Bern, Switzerland.

[2]Acoustic Robotics Systems Laboratory, Institute of Robotics and Intelligent Systems, Department of Mechanical and Process Engineering, ETH Zürich, 8803 Zürich, Switzerland.

[3]Department of Physics, RWTH Aachen University, 52074 Aachen, Germany.

[4]DWI - Leibniz Institute for Interactive Materials, 52074 Aachen, Germany.

*Corresponding author. Email: daniel.ahmed@unibe.ch

†These authors contributed equally to this work.

**Abstract**

The ability to transmit and redistribute mechanical power through gears, belts, and shafts underpins the versatility of conventional machines and robots. Delivering power remotely remains challenging where electrical cables, pneumatic lines or hydraulic connections are impractical. Overcoming this limitation could expand the capabilities of fluid-handling systems in sealed or hazardous environments, untethered robots and implantable devices. Ultrasound can transfer momentum to both solids and fluids without mechanical contact. However, its potential to generate, transform, and distribute mechanical power across a machine has yet to be fully explored. Here we introduce an ultrasound drivetrain that converts acoustic energy into rotational motion and into liquid jets for propulsion. Off-centre excitation of a submerged gear by a focused ultrasound beam drives continuous rotation in either direction. The gear rotates at approximately 1,000 rpm without wires, magnets or an input drive shaft. Compound gears transform and transmit rotation to spatially separated components, delivering an output torque of up to 600 μN m. We use this approach to pump liquid at 106 mL $min^{-1}$, grasp 10-g objects, manoeuvre a submersible and steer a wheeled robot on land and underwater. Our results demonstrate that rotational motion can be transmitted beyond the region and medium of ultrasound exposure, providing a foundation for modular, multifunctional machines and robots.

# Introduction

The generation, control, and transmission of mechanical power are fundamental to the operation of machines and robots, which often require distinct forms of mechanical output at different locations. Swimming relies on momentum exchange with the surrounding fluid[1–3], whereas terrestrial locomotion requires forces exerted against the ground through, e.g., wheels or legs[4–7]. Tasks such as pumping and grasping impose further demands, from continuous rotation to controlled displacement[8-10]. Meeting these needs often requires integrating multiple task-specific actuators, increasing system complexity.

Motor-driven machines have long relied on gears, belts and linkages to transform and transmit mechanical motion from its point of generation to functional components[11,12]. For machines operating in environments where direct access, or power delivery through electrical cables, pneumatic lines or hydraulic connections are impractical, generating and distributing mechanical power remotely remains a challenge. Combining remote actuation with mechanical transmission is particularly attractive for fluid-handling systems in sealed or hazardous environments, untethered robots and implantable devices such as micropumps or valves. Field-driven actuation offers contactless and spatially selective energy delivery[13–15]. The integration of field-driven actuation with mechanical transmission has been demonstrated in magnetically actuated gearboxes[16,17] and optically driven microgears[18–20], opening opportunities for new machine architectures. However, achieving high rotational speeds and sufficient torque across different rotor dimensions remains challenging because scale-dependent interactions between physical fields and mechanical components complicate design. A central challenge is to develop a contactless actuation approach that generates complementary mechanical outputs while retaining the ability to transform and distribute mechanical motion through transmissions.

Ultrasound offers a versatile physical basis for addressing this challenge. As a propagating mechanical wave, ultrasound can deliver energy and momentum over a distance without direct mechanical contact. Acoustic focusing, beam steering, and waveform modulation enable localized and programmable energy delivery, while acoustic radiation forces and acoustic streaming facilitate momentum transfer to both solids and fluids[21,22]. These properties underpin applications ranging from particle manipulation to micro- and nanorobotics[23–40] and robotic actuation at millimeter and centimetre scales[41, 42]. Particularly attractive is the ability of ultrasound to generate directional fluid jets for propulsion[43–46] and rotary motion through spatially asymmetric excitation [47–50]. Harnessing focused ultrasound to directly drive mechanical gears offers a route to high-speed rotary actuation without requiring magnetically responsive materials or specialized optical trapping structures. Coupling this rotary motion with mechanical transmissions allow mechanical power to be transmitted to spatially separated components, while the choice of gear ratios allows speed and torque to be tailored to different functional requirements. Combining direct fluidic thrust with gear-driven mechanical transmission offers a route to multifunctional machines powered by a common actuation modality.

Here, we introduce a focused-ultrasound actuation architecture that converts acoustic momentum into two complementary mechanical outputs: directional jet thrust and continuous rotation. A focused acoustic beam generates a liquid jet whose reaction provides thrust, whereas spatially asymmetric excitation of a submerged gear generates a driving torque. The position of the acoustic focus relative to the gear axis controls the direction and speed of rotation, while compound gear arrangements transform and transmit the resulting motion to downstream components. The ultrasound-driven gear requires no wiring, magnets or input drive shaft. We characterize how its rotation depends on focus position and drive voltage, reaching about 100 rad $s^{-1}$ with two tangent ultrasound beams. A freely rotating gear can enhance the acoustic streaming effect by approximately threefold. Furthermore, Mechanical transmission through gear arrangements delivers output torques of up to 600 μN m. We demonstrate feedback-controlled underwater manoeuvring, underwater wheeled locomotion with differential steering, pumping, mixing and grasping. We further integrate jet thrusters, gear-driven wheels and a pump into a multifunctional robotic platform. In a separate vehicle, we demonstrate transmission of rotational motion from a submerged gear to external wheels, allowing the vehicle to manoeuvre on land and underwater. By integrating direct fluidic thrust with gear-driven mechanical transmission, our approach extends ultrasound actuation beyond localized motion generation and provides a foundation for modular, multifunctional machines and robots.

# Results

## Ultrasound-driven thrust and mechanical transmission

We developed a focused-ultrasound actuation architecture that converts acoustic energy into both propulsive thrust and rotary mechanical motion (**Fig. 1a**). These complementary mechanical outputs enable direct fluidic propulsion and gear-mediated actuation, providing a common physical basis for locomotion and other mechanical functions. To demonstrate these capabilities, we developed robotic platforms incorporating independently driven wheels and acoustic jet thrusters. For underwater navigation, four independently controlled focused ultrasound beams generate directional thrust for navigation (**Fig. 1b**). Adjusting the excitation amplitude of individual thrusters modulates their jet strength, enabling differential thrust allocation for motion and attitude control (**Fig. 1c**). An ultrasound-driven system, consisting of a transducer and a multi-gear assembly, serves as the power source for driving underwater (**Fig. 1d** and **Movie S1**). Tuning the input power between the left and right driven trains steers the motion. For terrestrial operation, focused ultrasound is transmitted through liquid-filled coupling regions to actuate submerged driving gears, whose rotation is then mechanically transferred to the wheels (**Fig. 1e** and **Movie S2**). The driving gears are passive mechanical components that require no wiring, magnets or input drive shafts. Two independent liquid-coupling chambers assembled on each side accommodate the ultrasound-driven gear mechanisms. The first-stage gear is fully immersed to maintain acoustic coupling, while the compound gears transmit rotation to the corresponding wheel axles.

The actuation operates through two interconnected physical processes: acoustic momentum transfer to a fluid and asymmetric acoustic momentum transfer to a gear with mechanical transmission. First, a high-intensity focused ultrasound (HIFU) transducer concentrates acoustic energy within a localized region of the liquid. Navier-Stokes nonlinearities give rise to bulk streaming, producing a directional acoustic streaming jet. The resulting reaction force on the emitting transducer provides the propulsion mechanism. Second, focused ultrasound can generate continuous and reversible rotary motion by scattering asymmetrically at a gear. Displacing the acoustic focus relative to the gear axis creates an asymmetric interaction between the incident field, surrounding fluid, and gear surface. The resulting time-averaged hydrodynamic stresses can produce a net torque about the gear axis that is greater than the torque transferred through hydrodynamic interactions with the acoustic streaming jet alone. Changing the position of the acoustic focus relative to the gear axis provides a means of controlling the lever arm and thus the direction and speed of rotation. The resulting rotary motion is transformed and transmitted through compound gears, converting contactless ultrasound excitation into mechanically coupled actuation of downstream components.

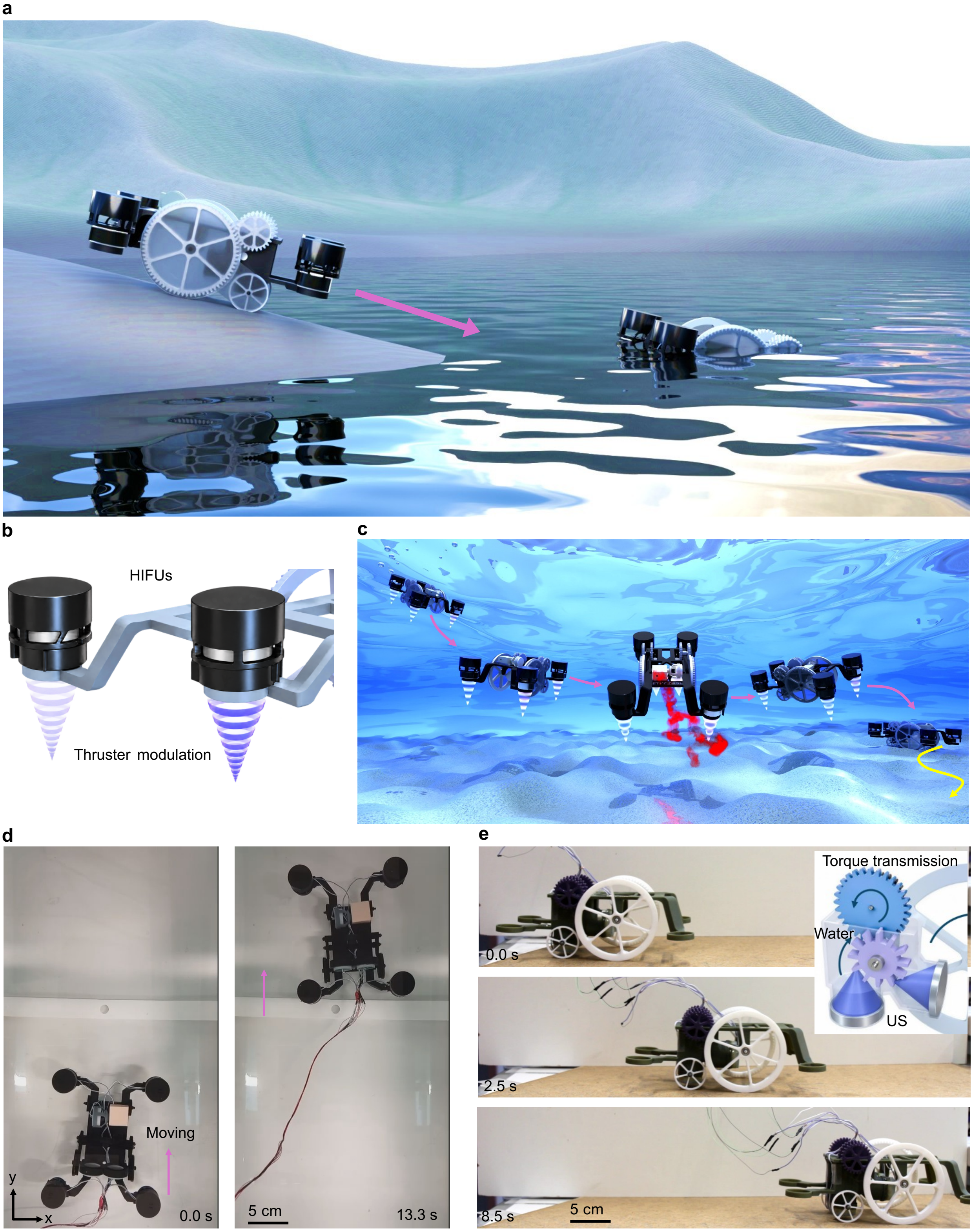

**Fig. 1 | Ultrasound-driven thrust and mechanical transmission.** **a** Conceptual illustration of locomotion on land and in water enabled by liquid-coupled acoustic actuation and geared mechanical transmission. **b** Illustration of an amplitude-modulated ultrasound jet thruster. **c** Conceptual illustration of underwater locomotion driven by independently addressable ultrasonic jet thrusters, enabling propulsion and maneuvering through thrust programming. The remotely operated vehicle performs a pumping task during motion. **d** Experimental prototype of the ultrasound-driven integrated vehicle driving on the bottom surface in water (same experiment as in Fig. 4b). **e** Experimental prototype of the ultrasound-driven wheeled vehicle driving on a dry surface out of water (same experiment as in Fig. 4g). The inset shows the focused-ultrasound-driven gear assembly that transfers rotation to wheels operating outside the coupling liquid.

## Spatial programming and mechanical transmission of ultrasound drivetrain

To understand how focused ultrasound generates rotary motion, we first investigated the interaction between the acoustic field and a submerged gear. Numerical simulations in the absence of the gear revealed a converging acoustic beam with a localized region of elevated acoustic pressure near the geometric focus and a symmetric pressure distribution about the beam axis (**Fig. 2a**). Introducing a standard spur gear (module, 1 mm; number of teeth, 10; outer diameter, 12 mm; bore diameter, 3 mm; thickness, 2 mm) into the acoustic field substantially altered the local pressure distribution through wave scattering and interference (**Fig. 2b**). Lateral displacement of the acoustic beam relative to the gear axis broke the symmetry of the acoustic loading, allowing the time-averaged stresses acting on the gear surface to generate a net driving torque about its axis.

Therefore, a defining feature of this actuation mechanism is the spatial programmability of rotary motion. When the acoustic focus is positioned on the same incident side, an offset from the gear axis produces clockwise (CW) or counterclockwise (CCW) rotation, respectively. Rotation was suppressed when the beam was aligned with the gear axis, consistent with the cancellation of opposing torque contributions. Excitation ultrasound from the opposite side produced a centrally symmetric rotational response (**Fig. 2c**). Thus, spatial positioning of the acoustic beam enabled bidirectional control of rotation. Continuous ultrasound excitation sustained high-speed rotation of the gear (**Fig. 2d** and **Movie S3**), which rapidly ceased upon removal of the acoustic excitation owing to mechanical and hydrodynamic resistance.

To quantify this spatial dependence, we independently varied the lateral offset $D$ and axial separation $L$ between the transducer and the gear at a fixed excitation frequency of 1.8 MHz and peak-to-peak driving voltages of 15 $V_{PP}$ and 45 $V_{PP}$. At $L = 25$ mm, the angular speed increased with the magnitude of the lateral offset, reached a maximum near $|D| = 4$ mm and subsequently decreased (**Fig. 2e**). This nonmonotonic dependence is consistent with a competition between the increasing asymmetry and the diminishing spatial overlap of the acoustic beam with the gear at large offsets. Reversing the sign of $D$ reversed the direction of rotation while largely preserving the angular speed. Similarly, at $D = 4$ mm, the angular speed peaked near $L = 25$ mm (**Fig. 2f**), consistent with the axial variation of the focused acoustic field and its coupling to the gear. Under the baseline configuration, the gear attained a maximum angular speed of $55 \pm 3$ rad $s^{-1}$ at $D = 4$ mm and $L = 25$ mm. **Supplementary Fig. S1a** shows that incorporating a bearing to reduce shaft friction increased the angular speed to approximately 87 rad $s^{-1}$, while simultaneous excitation from two transducers increased it to 103 rad $s^{-1}$ ($\approx 984$ rpm).

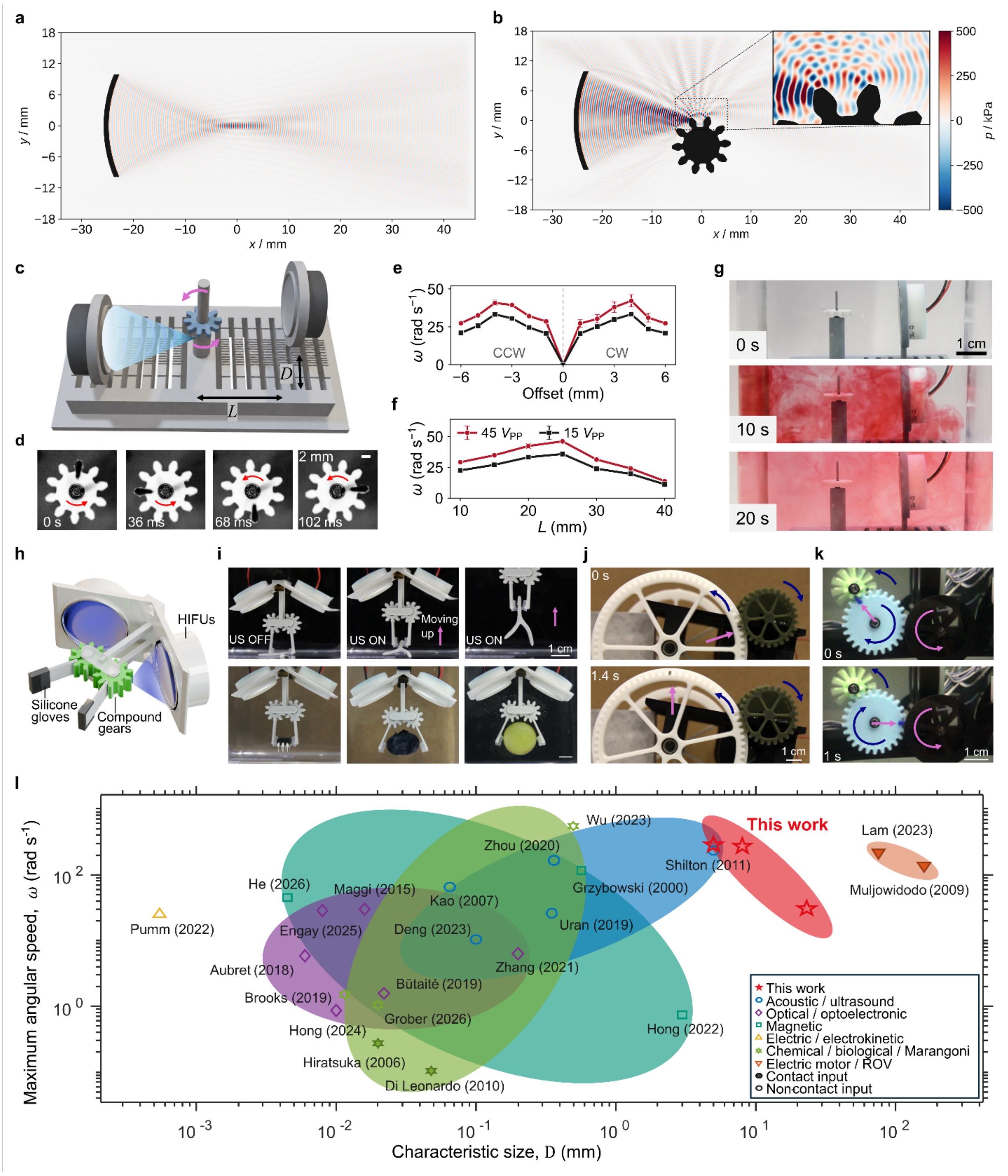

**Fig. 2 | Spatial programming and mechanical transmission of ultrasound-driven rotation.** **a** Numerical simulation with AcoDyn[51] of the acoustic pressure field generated by a focused ultrasound transducer. **b** The same field in the presence of a submerged spur gear; the inset shows the local acoustic field near the gear teeth. **c** Illustration of the experimental setup for spatially programmable bidirectional rotation. $L$ and $D$ denote the axial separation and lateral offset between the transducer and the gear, respectively. **d**, Time-lapse images of a 3D-printed spur gear undergoing sustained ultrasound-driven rotation. Red arrows indicate the direction of rotation. **e** Angular speed of the gear as a function of lateral offset $D$ at $L = 25$ mm. **f** Angular speed as a function of axial separation $L$ at $D = 4$ mm. Both at 1.8 MHz and nominal driving voltages of 15

and 45 $V_{PP}$; data are mean ± s.d. ($n = 5$). CW, clockwise; CCW, counterclockwise. **g** Time-lapse images showing enhanced dye dispersion induced by an ultrasound-driven rotating gear. **h** Illustration of an ultrasound-driven two-finger gripper comprising a pair of meshing compound gears that convert rotary motion into coordinated grasping motion. **i** Sequential images showing gripper actuation and the manipulation of objects with different geometries, sizes and mechanical properties (an electronic chip, a blueberry and a grape). **j** Transmission of rotary motion between compound gears of different diameters, illustrating gear-ratio-dependent speed conversion and reversal of rotation. **k** Multistage mechanical transmission of ultrasound-driven rotation through interconnected gears. **l** Comparison of maximum angular speed as a function of characteristic rotor size across different rotary actuation mechanisms. Red stars indicate the ultrasound-driven rotors developed in this work. Filled and open symbols denote contact and non-contact energy inputs, respectively.

To demonstrate the function of this ultrasound–rotor configuration, we used a single rotating gear to enhance fluid transport. We compared the dispersion of a water-soluble dye in a $30 \times 30 \times 30$ $mm^3$ chamber containing deionized water under three conditions (**Supplementary Fig. S2**). Without ultrasound, the dye remained localized for 20 s. Focused ultrasound alone (1.8 MHz, 30 $V_{PP}$) generated streaming of approximately 100 mm $s^{-1}$ but left regions of the water unaffected. Under identical excitation, the gear rotated at about 52 rad $s^{-1}$, corresponding to a rim speed of approximately 310 mm $s^{-1}$. The gear enhanced the acoustic streaming effect by approximately threefold and spread the dye throughout the water within 10–20 s (**Fig. 2g** and **Movie S4**). Mechanical rotation therefore enhances ultrasound-driven fluid transport.

Through direct interaction with the surrounding fluid, a rotating gear provides a mechanical interface through which acoustically generated motion can be transmitted, transformed and distributed among interconnected components. To demonstrate this capability, we coupled two compound gears to construct an ultrasound-driven two-finger gripper (**Fig. 2h**). The meshing gears coordinated the opposing motion of the two fingers, converting continuous rotary motion into a finite angular displacement for grasping. Silicone pads at the fingertips provided compliant contact with the manipulated objects. The gripper successfully grasped and lifted objects weighing up to 10 g, accommodating a range of geometries, sizes and mechanical properties, including blueberries, grapes, thumbtacks and three-dimensionally printed cylinders of different dimensions (**Fig. 2i** and **Movie S5**).

We further extended this principle from paired gears to multi-gear transmissions, enabling acoustically generated rotary motion to be transferred across spatially separated axes and mechanically reconfigured through gear geometry. Meshing gears of different diameters transmitted rotation between parallel shafts, with the relative angular speeds determined by the gear ratio (**Fig. 2j** and **Movie S6**). A more complex gear train further transmitted rotary motion through successive gear engagements and redirected it across different rotational axes (**Fig. 2k** and **Movie S6**). These configurations illustrate how a localized acoustic input can drive interconnected mechanical components beyond the region directly exposed to ultrasound. By selecting the gear ratios, shaft orientations and transmission topology, the speed, direction and spatial distribution of rotary motion can be mechanically programmed independently of the acoustic beam geometry.

Finally, we benchmarked the rotational performance of our ultrasound-driven gears against previously reported optical, magnetic, acoustic, electrokinetic and other rotary actuation systems (**Fig. 2l**). Across characteristic gear dimensions ranging from 5 to 23 mm, ultrasound-driven rotation reached angular speeds of up to 290 rad $s^{-1}$, approximately 2770 rpm (see **Supplementary Note S1**, **Fig. S1b–d,** and **Table S1**). The combination of high angular speeds and millimetre- to centimetre-scale rotor dimensions extends the operating range of contactless rotary actuation beyond that of many existing microscale rotary systems. Consequently, these results establish focused ultrasound as a contactless source of rotary motion that can be integrated with mechanical transmissions to power increasingly complex mechanical systems.

## Underwater mechanically transmitted locomotion and propulsion

To demonstrate how acoustic momentum can be converted into complementary modes of locomotion, we developed two underwater robotic platforms: a wheeled vehicle driven by ultrasound-powered gear trains and a four-jet submersible capable of three-dimensional maneuvering (**Fig. 3**). These platforms exploit mechanically transmitted rotary motion and direct fluidic thrust, respectively, to generate distinct forms of locomotion through a common acoustic actuation principle.

We first constructed a miniature wheeled vehicle (mass, 47.8 g; displaced volume, 37.05 $cm^3$; length × width × height, 77.0 mm×71.8 mm×51.3 mm) consisting of two independently actuated drive assemblies connected by a rigid chassis, together with passive supporting wheels and a counterweight (**Fig. 3a**). Two focused ultrasound transducers independently actuated the left and right gear trains. In each assembly, acoustic excitation rotated an immersed driving gear, and compound gears transmitted the resulting rotary motion to the corresponding wheel. Each drivetrain consisted of four gears with 12, 6, 25, and 27 teeth, respectively. The first gear (outside diameter, 27 mm) was directly actuated by focused ultrasound and rigidly coupled coaxially to the second gear, forming a compound gear. The second gear meshed with the third gear, which subsequently meshed with the fourth gear (outside diameter, 29 mm) rigidly coupled to the output wheel (rolling diameter, 30 mm). The first and second gears rotated at the same angular velocity. The third gear acted as an idler, and the overall transmission ratio was therefore $i = z_4/z_2 = 27/6=45$. This configuration converted contactless acoustic actuation into wheel–substrate traction, providing a mechanically mediated alternative to direct jet propulsion.

When both gear trains were activated at a nominal excitation voltage of 30 $V_{PP}$, the vehicle moved forward at an average translational speed of approximately 13 mm $s^{-1}$ (**Fig. 3b** and **Movie S7**). Accounting for buoyancy, rolling resistance, and hydrodynamic drag, the wheel-end torque required to sustain steady locomotion was estimated to be approximately 17.4 μN m per drivetrain (see **Supplementary Note S2**). To distinguish gear-mediated traction from direct fluid propulsion, we interrupted the mechanical transmission by removing an intermediate gear. Although the acoustically excited first gear continued rotating, the vehicle exhibited no detectable translation, establishing that mechanical transmission was necessary for vehicle locomotion under the tested conditions (**Supplementary Fig. S3**).

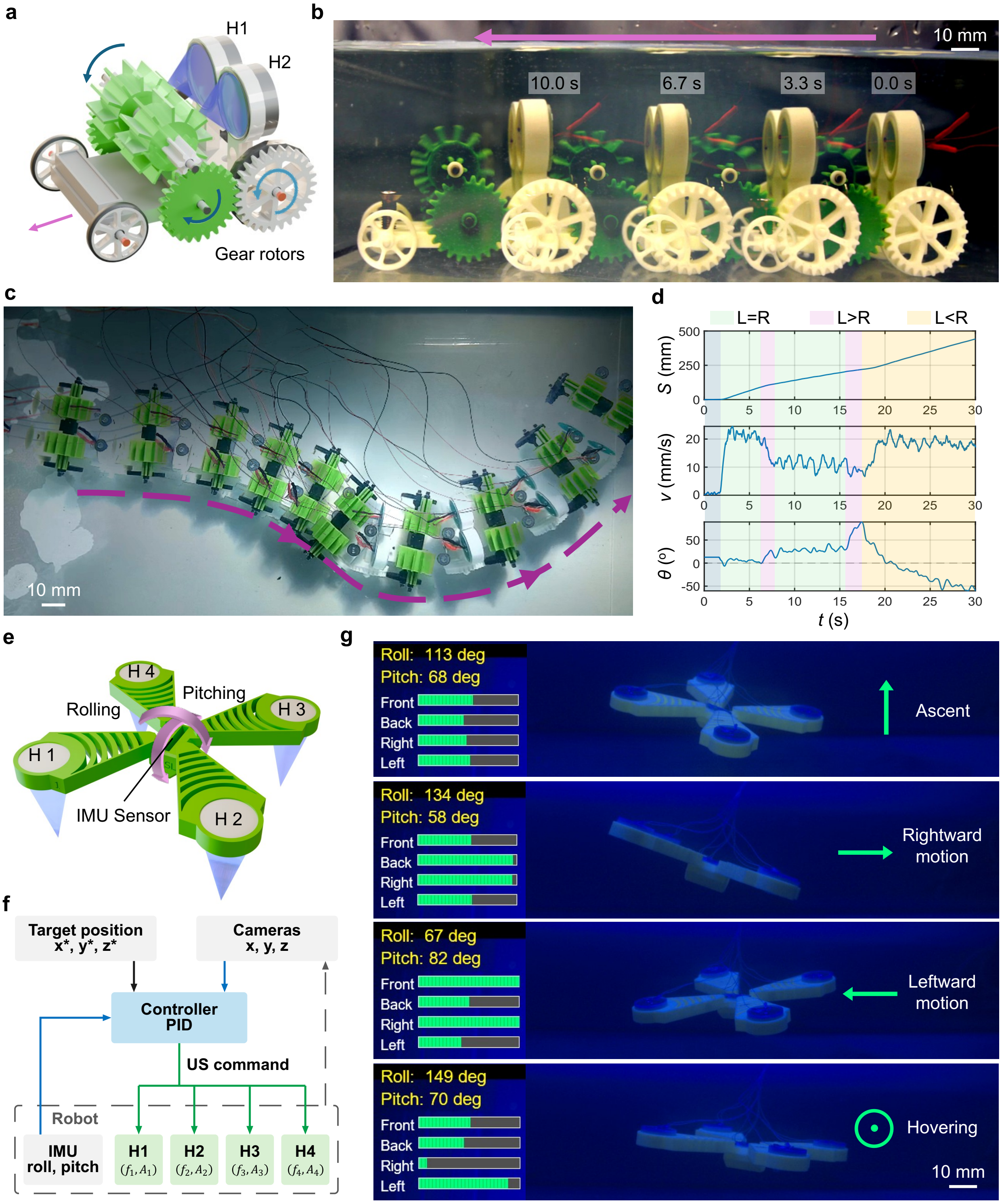

**Fig. 3 | Complementary modes of underwater locomotion through mechanical transmission and acoustic thrust.** **a** Illustration of the ultrasound-driven wheeled vehicle incorporating two independently actuated gear trains that transmit acoustically generated rotation to the wheels. **b** Superimposed images showing underwater wheeled locomotion through mechanical transmission. **c** Superimposed images showing the trajectory of the underwater wheeled vehicle during differential steering. **d** Time-resolved travel distance $S$, translational velocity $v$ and heading angle $\theta$ during successive steering commands. Shaded regions indicate equal or unequal excitation of the left (L) and right (R) gear trains. **e** Illustration of the four-jet submersible incorporating independently addressable high-intensity focused ultrasound transducers (H1–H4) and a central

inertial measurement unit (IMU). Differential thrust generates moments that control roll and pitch. **f** Closed-loop control architecture combining three-dimensional position measurements ($x$, $y$, $z$) from two orthogonally arranged cameras with onboard IMU feedback. The proportional–integral–derivative (PID) controller independently modulates the drive frequency $f_i$ and amplitude $A_i$ of each transducer $H_i$ to regulate the position and attitude. **g** Front-camera frames from a single run showing ascent, rightward motion, leftward motion and hovering. Roll and pitch are raw IMU sensor angles, which depend on how the sensor is mounted; at rest on the tank floor the submersible read 125° and 71°. Bars show the nominal drive amplitude of each transducer from 14 to 21 $V_{PP}$; an empty bar means 14 $V_{PP}$ or less. Brightness was increased equally in all frames.

Independent excitation of the two gear trains further enabled differential steering. Activating one side while leaving the other inactive generated an asymmetric wheel velocity, allowing the vehicle to turn in direction with a characteristic turning radius of approximately 50 mm (**Supplementary Fig. S4**). By dynamically adjusting the relative excitation of the left and right transducers, we programmed a continuous S-shaped trajectory (**Fig. 3c** and **Movie S8**). Motion tracking revealed the corresponding evolution of travel distance, translational speed, and heading angle during successive steering commands, with a maximum translational speed exceeding 20 mm $s^{-1}$ at a nominal excitation voltage of 45 $V_{PP}$ (**Fig. 3d**).

Next, the submersible incorporates four independently addressable HIFU transducers (H1–H4) arranged around a central frame, with an inertial measurement unit (IMU) for real-time attitude sensing (**Fig. 3e**). Each thruster transfers acoustic momentum to the surrounding water, producing a directional flow and a corresponding propulsive reaction force along its thrust axis. The distribution of thrust among the four transducers determines both the resultant propulsive force and the moments about the submersible's centre of mass. For a horizontally oriented submersible whose four thrusters all point downward, changing the thrust of all four together primarily regulates vertical motion, while unequal thrust controls roll and pitch. Tilting the submersible redirects part of the resultant thrust horizontally, enabling lateral translation without mechanical steering surfaces or rotating propellers.

To achieve coordinated underwater maneuvering, we implemented a vision- and IMU-based feedback control system (**Fig. 3f**). Two orthogonally positioned cameras tracked the submersible's three-dimensional position, while the onboard IMU measured its roll and pitch angles. A PID controller compared the measured states with their references and adjusted the excitation commands delivered to the four thrusters. By redistributing thrust among the four thrusters, the vehicle demonstrated vertical ascent, lateral translation, and hovering (**Fig. 3g** and **Movie S9**). These demonstrations establish that independently modulated acoustic thrust can allow for feedback-controlled three-dimensional maneuvering without rotating propellers. To summarize, these demonstrations establish two complementary routes for ultrasound-powered locomotion: mechanically transmitted rotation that generates traction against a solid surface and direct momentum transfer to the surrounding fluid. Combining these actuation routes provides a basis for multifunctional machines incorporating both fluidic propulsion and geared mechanical actuation.

## Multifunctional mechanical actuation

To investigate whether the ultrasound actuation architecture could support diverse mechanical functions within a single robotic system, we integrated the four-jet submersible with two independently driven wheel assemblies, creating a multifunctional remotely operated vehicle (ROV) with interchangeable functional modules (**Fig. 4a**). The resulting platform combines direct acoustic propulsion for free-swimming navigation with gear-mediated mechanical actuation for substrate-supported locomotion and auxiliary tasks.

We then evaluated the integrated ROV in underwater operation. Activating the two wheel-driving transducers (H5 and H6) at 1.8 MHz and a nominal excitation voltage of 30 $V_{PP}$ propelled the vehicle along the bottom of a water tank at an average speed of 15.7 mm $s^{-1}$ (**Fig. 4b**). For free-swimming navigation, the four vertically oriented thrusters (H1–H4) provided differential thrust for attitude adjustment and trajectory control. Selective excitation of H1 and H4 at a nominal 30 $V_{PP}$ induced body tilting and redirected the net thrust, allowing the ROV to follow a curved underwater trajectory (**Fig. 4c** and **Movie S10**).

During navigation, the rotary pumping module could also be activated to release fluid in a directed manner, demonstrating the integration of direct acoustic propulsion and rotary fluid transport within a single mobile platform. The pump consists of a 23 mm×23mm×7.5 mm housing containing a cylindrical chamber (19 mm in diameter and 5 mm in height), with a 6-mm-diameter inlet and a 3-mm-diameter outlet. A gear-shaped rotor was mounted inside the chamber on a 1-mm-diameter shaft supported by a bearing. Incoming focused ultrasound drove the internal rotor without requiring a mechanical drive shaft connecting the rotor to a motor. At a nominal excitation voltage of 45 $V_{PP}$, the rotor reached an angular speed of approximately 42 rad $s^{-1}$, generating a circulating flow that expelled liquid through the outlet. The resulting outlet jets exhibited comparable initial velocities of approximately 251 mm $s^{-1}$, corresponding to an estimated volumetric flow rate of 106 mL $min^{-1}$ per pump, calculated as $Q = Av = \pi d^2 v/4$, where $Q$ is the volumetric flow rate, $A$ is the cross-sectional area of the outlet, $d$ is the outlet diameter, and $v$ is the mean outlet flow velocity. (**Supplementary Fig. S5**). In another demonstration, when the ROV approached the water surface under collective jet excitation, the acoustically induced flow generated a visible water fountain extending above the interface as well as vaporization of water (**Fig. 4d** and **Movie S10**). The pumping and fountain demonstrations collectively showcase the versatility of the ROV platform, enabling rapid switching between different modules to deliver a wide range of functional outputs.

Finally, we constructed a separate wheeled vehicle (mass, 165 g; length × width × height, 178 mm×137 mm×77 mm) to investigate whether mechanically transmitted acoustic actuation could support locomotion beyond liquid environments (**Fig. 4e**). The vehicle comprised two independently actuated drivetrains, each consisting of an immersed driving rotor (outside diameter, 25.1 mm) actuated by two orthogonally arranged focused ultrasound transducers. Rotary motion was transmitted to the corresponding external wheel (diameter, 75 mm) through a two-stage compound gear transmission comprising four gears with 11, 29, 27, and 70 teeth, respectively, yielding an overall reduction ratio of approximately 6.84:1 (**Fig. 4f and Movie S11**). This architecture preserved the liquid coupling required for acoustic rotary actuation while enabling wheel–substrate traction outside the coupling liquid. At a nominal excitation voltage of 45 $V_{PP}$, the vehicle traveled over a dry, flat surface at an average speed of approximately $38.4 \text{ mm s}^{-1}$ (**Fig. 4g**). Based on the estimated rolling resistance, the wheel-end torque required to sustain steady locomotion was approximately 607 μN m per drivetrain (see **Supplementary Note S2**).

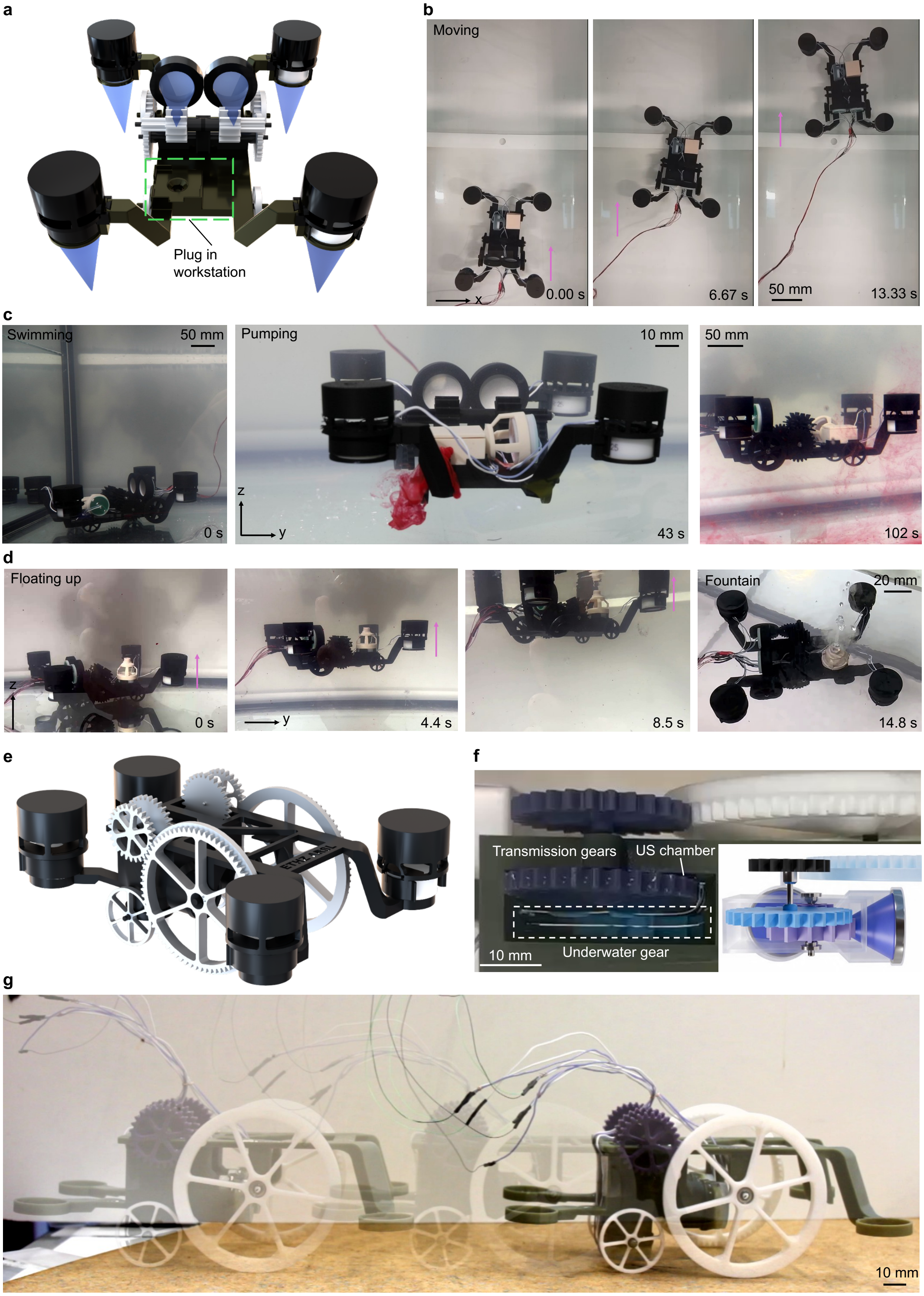

**Fig. 4 | Multifunctional acoustic actuation and robotic mobility in water and on land.** **a** Illustration of the integrated ultrasound-driven remotely operated vehicle (ROV), combining four acoustic thrusters for underwater propulsion, two gear-driven wheel assemblies and a plug-in workstation for interchangeable functional devices. **b** Time-lapse images (top view) of the ROV driving along the tank floor on its gear-driven wheels. **c** Time-lapse images of the ROV swimming and releasing dye from the acoustic pumping module. **d** Ascent of the ROV toward the water surface and generation of a visible water fountain, accompanied by vaporization of water, through collective acoustic excitation. **e** Illustration of a separate wheeled vehicle that integrates a liquid-coupled acoustic rotor with mechanically driven wheels operating outside the coupling liquid. **f** Close-up image of the transmission from the submerged gear in the water-filled ultrasound (US) chamber to the external wheel. Inset: illustration of the chamber and transducer. **g** Superimposed images of the experimental prototype of this vehicle moving on a dry surface out of water.

Consequently, these demonstrations establish a common acoustic actuation principle for jet propulsion, wheeled locomotion, fluid transport, and manipulation. By exploiting mechanical transmission, mechanical architecture design can transform acoustically generated rotation into distinct functional outputs. Mechanical transmission also enables work beyond the acoustic coupling medium, expanding both the functional and environmental versatility of ultrasound-powered machines.

## Discussion

We have demonstrated a focused-ultrasound actuation architecture that converts acoustic energy into two complementary mechanical outputs: directional thrust and continuous, reversible rotation. Whereas direct momentum transfer to a fluid generates thrust for propulsion and maneuvering, converting acoustic momentum into rotary motion provides access to the extensive design space of conventional mechanical transmissions. Through gear assemblies, acoustically generated rotation can be transformed, redirected, and distributed to different functional components, with gear ratios offering a route to tailor speed and torque. The central advance, therefore, is not the generation of acoustic forces or rotary motion alone, but their integration with mechanical transmission to enable diverse mechanical functions through a common physical actuation principle. Our demonstrations of jet propulsion, wheeled locomotion, pumping, vaporizing, and grasping illustrate this versatility.

A key consequence of this approach is that mechanical functionality depends not only on the direct interaction of the acoustic field with matter, but also on the mechanical architecture through which the resulting motion is transmitted and transformed. The design problem therefore shifts from engineering a specific acoustic interaction for each task to engineering a transmission that transforms a common acoustic input into the required mechanical output. Integrating direct acoustic thrust with mechanically transmitted actuation enables complementary locomotion modes and auxiliary mechanical functions within a single robotic platform. Furthermore, mechanical transmission separates the physical conditions required for acoustic energy conversion from those under which mechanical work is performed. This capability is particularly evident in the wheeled vehicle that drives on land, where acoustic energy conversion occurs within a liquid-filled region while rotary motion is transmitted to wheels operating outside it. Consequently, the vehicle can drive outside the water without changing the underlying rotary actuation mechanism, demonstrating how mechanical transmission can extend acoustic actuation beyond the constraints of its coupling medium.

A quantitative understanding of acoustic–mechanical energy conversion will be essential for optimizing this architecture. The current physical framework relates to acoustic energy transfer, rotor dynamics, and mechanical transmission. However, the individual contributions of oscillatory and steady fluid-structure interaction remain to be quantified, especially the varying influences of gear presence, gear rotation, gear inertia, and gear shape on torque generation. Direct measurements of torque, load-dependent rotational speed, and input acoustic power will establish the available mechanical power, energy conversion efficiency, and their dependence on rotor geometry and excitation conditions. Characterizing mechanical transmission under different gear ratios and loading conditions will further establish its capacity to transform speed and torque. The current robotic platforms rely on wired transducers and external feedback infrastructure. Future developments in phased-array focusing, integrated drive electronics, and coupled acoustic–hydrodynamic design could enable more precise spatial actuation control, improved mechanical output, and more compact and autonomous systems.

More broadly, this work suggests a strategy for designing machines in which acoustic energy delivery and mechanical functionality can be considered separately. The ability to excite passive mechanical components without electrical connections or input drive shafts could offer advantages in confined or mechanically inaccessible environments. For example, rotation could be generated within enclosed fluid-handling devices without a drive shaft penetrating the housing (which is important, e.g., when dealing with hazardous fluids that must not leak out) or distributed through mechanical transmissions to components for which direct acoustic excitation is impractical. By combining the versatility of acoustic momentum transfer with the extensive design space of mechanical transmission, our approach establishes a framework for ultrasound-powered machines in which acoustic energy delivery and mechanical functionality can be engineered separately—from integrated fluid-handling devices to multifunctional robots operating across different environments.

## Methods

### Experimental setup

Transducers with a curved surface (diameter 20 mm, height 10 mm, focal length 25 mm; HaiyuTech) were used to generate sound waves. An electronic function generator (AFG-3011C, Tektronix) and an amplifier (0–60 $V_{PP}$, ×15 amplification; HighWave 3.2, Digitum-Elektronik) with tunable excitation frequencies and voltages were used to drive the transducers. Unless stated otherwise, the drive was a 1.8-MHz square wave. All voltages are nominal values, that is, the function-generator amplitude multiplied by the amplifier gain. Thin wires connected each transducer to the external electronics. A larger glass water tank measuring 80 cm × 35 cm × 45 cm with a wall thickness of 10 mm was used to maintain the aquatic environment for vehicles. A smaller plastic water tank measuring 80 mm × 80 mm × 80 mm with a wall thickness of 2 mm was used to maintain the aquatic environment for characterization of gear rotation. For experiments underwater, components including the ultrasound transducers, gears and vehicles were immersed in deionized water. For experiments with the vehicle moving on a dry surface, only the first drive gear was immersed in deionized water. In all gear-driving experiments, the central axis of each transducer was aligned with the midplane of the corresponding gear, with the rotational axis of the gear oriented perpendicular to the acoustic axis of the transducer.

## Prototypes of these robotic demonstrators

Substrates, buoyancy units, gears, the submersible and other vehicles were 3D printed using a Bambu Lab X1 Carbon printer with PLA Basic (Bambu Lab; purchased in 2025; density 1.25 g $cm^{-3}$). The gear ratios were designed to regulate the output rotational speed and torque. The gear ratio is defined as $i = z_2/z_1 = d_2/d_1$, where $z$ and $d$ denote the number of teeth and the pitch diameter, respectively, and subscripts 1 and 2 refer to the driving and driven gears. The output angular velocity scales inversely with the gear ratio, $\omega_2 = \omega_1/i$.

## Imaging and analysis

The characterization of gear rotational speed was recorded with a high-speed camera (Chronos 1.4, Kron Technologies) at 200–500 frames per second. The macroscale motion of vehicles was recorded with a full-frame camera (Canon 6D and 24–70-mm camera lens, Canon) at 30 frames per second. Recorded footage was analysed in ImageJ. Statistical analyses were conducted using Excel (version 16.54) and MATLAB (version R2021b).

## Submersible actuation and control

The submersible carried four focused ultrasound transducers at its front, back, right and left. Each transducer was driven by one channel of two dual-channel function generators (AFG1062, Tektronix). The drive was a 1.75-MHz square wave, and thrust was adjusted through its amplitude. The baseline amplitude $V_0$ was 17.5 $V_{PP}$, and each channel was limited to 8.4–21 $V_{PP}$. Thin wires connected the submersible to the external electronics.

Two cameras viewed the tank from the front (1,280 × 720 pixels) and side (640 × 480 pixels). The front camera gave the lateral and vertical position, and the side camera gave the depth. In each view, the operator marked the submersible and a target position, and the submersible was then tracked with the CSRT algorithm in OpenCV. The position error was the pixel offset between the tracked position and the target. An onboard inertial measurement unit (MPU-6050; ±8 *g* range, 21 Hz filter bandwidth) was read by a microcontroller (Arduino UNO) and streamed at just under 20 Hz. Roll $\varphi$ and pitch $\theta$ were calculated from the accelerometer signals as $\varphi = atan2(a_y, a_z)$ and $\theta = atan2\left(-a_x, \sqrt{a_y^2 + a_z^2}\right)$ and averaged over the last ten samples. Attitude errors were taken relative to the readings recorded with the submersible level. Gyroscope data were not used.

The control software was written in Python. Camera errors were smoothed exponentially (weight 0.35 for the newest sample) and an 8-pixel deadband was applied. Three proportional–integral–derivative (PID) controllers converted the lateral, depth and vertical errors into amplitude corrections $u_x$, $u_y$ and $u_z$, each limited to ±2.8 $V_{PP}$. Two further PID controllers converted the roll and pitch errors into amplitude corrections $u_\varphi$ and $u_\theta$, each limited to ±3.5 $V_{PP}$ and active only for errors above 2°. The corrections were added to the baseline amplitude: $V_{\text{front}} = V_0 + u_z - u_y - u_\theta$, $V_{\text{back}} = V_0 + u_z + u_y + u_\theta$, $V_{\text{right}} = V_0 + u_z + u_x + u_\varphi$ and $V_{\text{left}} = V_0 + u_z - u_x - u_\varphi$. The resulting amplitudes were sent to the function generators at up to 20 Hz. The operator could override the automatic control from the keyboard.

## Simulations and theoretical analysis

The fluid dynamics is governed by the compressible Navier-Stokes equations (including the continuity equation), and fluid-structure interactions are modelled through no-slip boundary conditions on surfaces of the gear and the transducer. Steady forces and torques acting on the robot are synonymous with steady streaming ranging into the far field or interact with other structures. Steady streaming occurs due to (i) the nonlinear terms in the Navier-Stokes equations and (ii) the immersed objects co-oscillating relative to the fluid. At small ultrasound intensities, both effects scale quadratically with the oscillation amplitudes of the pressure and velocity fields, as the Navier-Stokes equations show. When the gear is moved into the HIFU focus region, the latter effect is amplified: The higher fluid oscillation amplitude increases the relative oscillation amplitude between the fluid and the gear, thus increasing streaming velocity.

We model the ultrasound transducer as a spherical cap $C$ with diameter $d = 20$ mm and curvature radius $R = 25$ mm$R = 25\,mm\,f = 1.8$ MHz normal to its surface and with uniform phase and amplitude throughout. We performed two numerical simulations by solving the compressible Navier-Stokes equations directly in the finite-volume-based multi-physics framework AcoDyn[51], modelling the acoustic radiation and streaming into a water-filled channel and a channel containing a gear structure submerged in water. Due to the computational complexity of these simulations, we limited them to 2D. We present and discuss the results in the Results section of this article. In the following paragraphs, we argue, based on analytical comparisons and additional assumptions, that these results are comparable to 3D results.Applying the common approximation of fluid irrotationality and a small transducer oscillation amplitude relative to transducer size, the fluid is governed by the pressure wave equation [53]

$$(\Delta + k^2)\hat{p} = 0,\ \hat{v} = \frac{-i}{\rho\omega}\nabla\hat{p}, \tag{1}$$

with wave number $k = \frac{2\pi f}{c}$, speed of sound $c = 1500$ m $s^{-1}$, angular frequency $\omega = 2\pi f$, frequency $f$, density $\rho$, imaginary unit $i$, and complex amplitude notation $X(t) = Re\left(\hat{X}\, e^{-i\omega t}\right)$, where $Re$ denotes the real part and the placeholder $X$ stands for pressure $p$ and velocity $v$. Neglecting the unknown pressure term of the Kirchhoff-Helmholtz integral [53], the exact solution reduces to the Rayleigh integral [53]

$$\hat{p}^{\,3\mathrm{D}} = -\frac{ip\omega}{2\pi}\int_C d^2r'\ \frac{e^{ik|r-r'|}}{|r-r'|}\hat{v}\cdot n, \tag{2}$$

$$\hat{p}^{\,2\mathrm{D}} = -\frac{e^{-\frac{i\pi}{4}}p\omega}{\sqrt{2\pi k}}\int_C dr'\ \frac{e^{ik|r-r'|}}{\sqrt{|r-r'|}}\hat{v}\cdot n, \tag{3}$$

where $n$ is the unit normal vector. The normal velocity amplitude $|\hat{v}\cdot n|$ was measured experimentally to be 68 mm $s^{-1}$.

Since the time-averaged energy density

$$\langle e \rangle = \frac{|\hat{p}|^2}{4\rho c^2} + \frac{\rho}{4}|\hat{v}|^2, \tag{4}$$

scales quadratically with the pressure and velocity oscillation amplitudes, as does acoustic streaming, we postulate that it is a suitable measure for force and torque generation. From the results shown in **Supplementary Fig. S6**, we observe that in 2D and in 3D, the HIFU focuses on its center of curvature. However, in 3D, the focus is sharper than in 2D and the maximum value is approximately one order of magnitude larger. Hence, we conclude that the 2D simulation results mirror the 3D situation, except that they quantitatively underestimate the torque on the gear by at most one order of magnitude; probably they are closer, because the 3D focus region is clearly smaller than a gear (tooth) is wide.

The direct numerical simulations were conducted with the finite volume multi-physics framework AcoDyn[51]. The transducer was placed to the left of a 64 mm long and 20 mm wide rectangular fluid domain and represented as a cutout in the domain geometry. For the second simulation, the gear was introduced at the focal point at $x = 0$ mm in the same manner, with the gear’s center positioned at $x = -5$ mm. The ultrasound wave was then generated using a Dirichlet pressure boundary condition (BC) at the transducer’s inner surface, oscillating at 1.8 MHz with a pressure amplitude of 0.1 MPa. While the transducer in the experimental setup could be driven with a square wave, the simulation uses a sinusoidal wave function. Both the transducer surface and the fluid in the boundary layer have inertia, which will smooth out the high-frequency components of the square wave. Assuming a sinusoidal wave front at the transducer surface is therefore a sufficiently accurate model of the physical system, while conserving boundary consistency in the simulated fluid domain. Because sound propagation is modelled through a direct numerical simulation of the compressible Navier-Stokes equations, this boundary condition is sufficient to form a wave. On the outer surface of the transducer, and on the surface of the gear, no-slip BCs with a surface velocity of 0 m/s were chosen.

To prevent reflections from the outer fluid-domain boundaries back into the fluid domain, an 8 mm-thick sponge layer was added as padding around the outer boundaries. These padding layers act as implicit forcing zones[52] along the boundary normals, forcing the velocity magnitude to zero. This acts as an effective volume force that gradually decimates the momentum of the fluid as it approaches the edges of the simulation domain while suppressing the reflected wave sufficiently for realistic acoustic streaming effects to materialize. Forcing of the density and pressure fields follows naturally through the momentum-pressure coupling inherent to the SIMPLEC[54] method.

Because of the high ultrasound frequency, the spatial and temporal resolution must be uniformly high to avoid aliasing and under sampling. As such, the simulations were conducted only in 2D, as a full 3D simulation would not have been possible with the computational resources available. For the material parameters of the simulated fluid, a density of 998.2 $kg/m^3$ with the speed of sound at 1484 m/s as well as dynamic shear and bulk viscosities of 1.002 mPa s and 2.04 mPa s, respectively, were chosen. These correspond to water at atmospheric pressure and room temperature.

# References

[1] Wang, B. et al. Adaptive multimodal swimming gaits in a reconfigurable modular soft robotic fish. *Sci. Adv.* **12**, eaea1299 (2026).

[2] Wang, T. et al. A versatile jellyfish-like robotic platform for effective underwater propulsion and manipulation. *Sci. Adv.* **9**, eadg0292 (2023).

[3] Tack, N. B., Du Clos, K. T. & Gemmell, B. J. Fish can use coordinated fin motions to recapture their own vortex wake energy. *R. Soc. Open Sci.* **11**, 231265 (2024).

[4] Lee, J.-Y. et al. Variable-stiffness–morphing wheel inspired by the surface tension of a liquid droplet. *Sci. Robot.* **9**, eadl2067 (2024).

[5] Lai, Y. et al. An agile multimodal microrobot with architected passively morphing wheels. *Sci. Adv.* **10**, eadp1176 (2024).

[6] Yin, S. et al. Amphibious passive adaptation in untethered soft robots. *Proc. Natl Acad. Sci. USA* **123**, e2532988123 (2026).

[7] Baines, R. et al. Multi-environment robotic transitions through adaptive morphogenesis. *Nature* **610**, 283–289 (2022).

[8] Smith, M., Cacucciolo, V. & Shea, H. Fiber pumps for wearable fluidic systems. *Science* **379**, 1327–1332 (2023).

[9] Eom, J. et al. MOGrip: gripper for multiobject grasping in pick-and-place tasks using translational movements of fingers. *Sci. Robot.* **9**, eado3939 (2024).

[10] Cacucciolo, V. et al. Stretchable pumps for soft machines. *Nature* **572**, 516–519 (2019).

[11] Mandralis, I., Nemovi, R., Ramezani, A., Murray, R. M. & Gharib, M. ATMO: an aerially transforming morphobot for dynamic ground-aerial transition. *Commun. Eng.* **4**, 74 (2025).

[12] Shin, W. D. et al. Aerial and ground locomotion of winged drones powered by a single actuator. *npj Robot.* **4**, 51 (2026).

[13] Deng, Z., Li, K., Priimagi, A. & Zeng, H. Light-steerable locomotion using zero-elastic-energy modes. *Nat. Mater.* **23**, 1728–1735 (2024).

[14] Zhang, C. et al. 3D-printed dynamic liquid crystal elastomer composites with adaptive reconfiguration showing multimodal, light-driven, strider-inspired locomotion at the air–water interface. *Adv. Mater.* **38**, e23039 (2026).

[15] Mukhopadhyay, A. K. et al. Automated decision-making by chemical echolocation in active droplets. *Proc. Natl Acad. Sci. USA* **123**, e2526773123 (2026).

[16] Hong, C. et al. Magnetically actuated gearbox for the wireless control of millimeter-scale robots. *Sci. Robot.* **7**, eabo4401 (2022).

[17] Atallah, K. & Howe, D. A novel high-performance magnetic gear. *IEEE Trans. Magn.* **37**, 2844–2846 (2001).

[18] Wang, G. et al. Microscopic geared metamachines. *Nat. Commun.* **16**, 7767 (2025).

[19] Zhang, S. et al. Reconfigurable multi-component micromachines driven by optoelectronic tweezers. *Nat. Commun.* **12**, 5349 (2021).

[20] Wu, Y., Liu, Y., Jiang, C. & Tao, S. Optically driven microgear transmission system via optical, hydrodynamic, and frictional coupling. *Nano Lett.* **25**, 13387–13393 (2025).

[21] Bruus, H. Acoustofluidics 7: the acoustic radiation force on small particles. *Lab Chip* **12**, 1014–1021 (2012).

[22] Eckart, C. Vortices and streams caused by sound waves. *Phys. Rev.* **73**, 68–76 (1948).

[23] Li, T. et al. Robot-assisted chirality-tunable acoustic vortex tweezers for contactless, multifunctional, 4-DOF object manipulation. *Sci. Adv.* **10**, eadm7698 (2024).

[24] Zhang, Z., Zhang, J., Molnar, A. C. & Cohen, I. Ultrasound-driven electronically programmable microbubbles. *Sci. Adv.* **12**, eaeg5408 (2026).

[25] Luo, Y. et al. Superselective embolic particle guidance in vessel networks via shape-adaptive acoustic manipulation. *Nat. Commun.* **16**, 254 (2025).

[26] Qiu, T. et al. Wireless actuation with functional acoustic surfaces. *Appl. Phys. Lett.* **109**, 191602 (2016).

[27] Marzo, A. & Drinkwater, B. W. Holographic acoustic tweezers. *Proc. Natl Acad. Sci. USA* **116**, 84–89 (2019).

[28] Wu, Q. et al. Space-time acoustofluidic tweezers for dynamic and selective manipulation of microparticles. *Sci. Adv.* **12**, eaee2983 (2026).

[29] Melde, K., Mark, A. G., Qiu, T. & Fischer, P. Holograms for acoustics. *Nature* **537**, 518–522 (2016).

[30] Miao, Z. et al. Acoustically powered micro-clampbot for single-particle transportation. *Sci. Adv.* **11**, eady3213 (2025).

[31] Mahkam, N. et al. Multiorifice acoustic microrobot for boundary-free multimodal 3D swimming. *Proc. Natl Acad. Sci. USA* **122**, e2417111122 (2025).

[32] Han, H. et al. Imaging-guided bioresorbable acoustic hydrogel microrobots. *Sci. Robot.* **9**, eadp3593 (2024).

[33] Dillinger, C., Nama, N. & Ahmed, D. Ultrasound-activated ciliary bands for microrobotic systems inspired by starfish. *Nat. Commun.* **12**, 6455 (2021).

[34] Zhang, Z., Shi, Z. & Ahmed, D. SonoTransformers: transformable acoustically activated wireless microscale machines. *Proc. Natl Acad. Sci. USA* **121**, e2314661121 (2024).

[35] Kaynak, M. et al. Acoustic actuation of bioinspired microswimmers. *Lab Chip* **17**, 395–400 (2017).

[36] Jooss, V. M., Bolten, J. S., Huwyler, J. & Ahmed, D. In vivo acoustic manipulation of microparticles in zebrafish embryos. *Sci. Adv.* **8**, eabm2785 (2022).

[37] Zhang, S. P. et al. Digital acoustofluidics enables contactless and programmable liquid handling. *Nat. Commun.* **9**, 2928 (2018).

[38] Ahmed, D. et al. Artificial swimmers propelled by acoustically activated flagella. *Nano Lett.* **16**, 4968–4974 (2016).

[39] Medany, M., Piglia, L., Achenbach, L., Mukkavilli, S. K. & Ahmed, D. Model-based reinforcement learning for ultrasound-driven autonomous microrobots. *Nat. Mach. Intell.* **7**, 1076–1090 (2025).

[40] Medany, M., Nama, N. & Ahmed, D. Ultrasound-induced particle dynamics in pathological vascular vortices. Preprint at *bioRxiv* https://doi.org/10.1101/2025.10.23.684129 (2025).

[41] Shi, Z. et al. Ultrasound-driven programmable artificial muscles. *Nature* **646**, 1096–1104 (2025).

[42] Hao, B. et al. Focused ultrasound enables selective actuation and Newton-level force output of untethered soft robots. *Nat. Commun.* **15**, 5197 (2024).

[43] Li, J. et al. Three dimensional acoustic tweezers with vortex streaming. *Commun. Phys.* **4**, 113 (2021).

[44] Li, T. et al. Airborne acoustic vortex end effector-based contactless, multi-mode, programmable control of object surfing. *Adv. Mater. Technol.* **9**, 2400564 (2024).

[45] Ellouzi, C. et al. Miniature robotic swimmer with precise 2D motion control via acoustic vortex-induced propulsion. *Adv. Sci.* **13**, e15389 (2026).

[46] Zheng, X., Liu, J., Wang, L., Chen, S. & Liu, Z. Development of a pump-jet piezoelectric swimmer with acoustic radiation actuation. *Smart Mater. Struct.* **33**, 095015 (2024).

[47] Sabrina, S. et al. Shape-directed microspinners powered by ultrasound. *ACS Nano* **12**, 2939–2947 (2018).

[48] Kaynak, M. et al. Acoustofluidic actuation of in situ fabricated microrotors. *Lab Chip* **16**, 3532–3537 (2016).

[49] Zhou, Y., Wang, H., Ma, Z., Yang, J. K. W. & Ai, Y. Acoustic vibration-induced actuation of multiple microrotors in microfluidics. *Adv. Mater. Technol.* **5**, 2000323 (2020).

[50] Kaynak, M., Dirix, P. & Sakar, M. S. Addressable acoustic actuation of 3D printed soft robotic microsystems. *Adv. Sci.* **7**, 2001120 (2020).

[51] Paskert, A. & Wittkowski, R. AcoDyn Multi-Physics, URL: https://acodyn.com/

[52] Peric, R & Abdel-Maksoud M. Minimizing undesired wave reflection at the domain boundaries in flow simulations with forcing zones. Technische Universität Hamburg, Schriftenreihe Schiffbau 713 (2019).

[53] Williams, E. G. Fourier Acoustics: Sound Radiation and Nearfield Acoustical Holography. Academic Press (1999).

[54] Jasak, H. Error analysis and estimation in the Finite Volume method with applications to fluid flows. (1996).

## Acknowledgments

**Funding:** D.A. acknowledges funding from the European Research Council (ERC) under the European Union’s Horizon 2020 Research and Innovation Programme (Grant Agreement No. 853309, SONOBOTS), the European Union’s Horizon Europe Research and Innovation Programme and the Swiss State Secretariat for Education, Research and Innovation (SERI) under the SONOCRAFT project (Grant Agreement No. 101187842), the Swiss National Science Foundation (SNSF; MINT 2022, Grant Agreement No. 213058), and the European Research Council under the European Union’s Horizon Europe Research and Innovation Programme through the ERC Proof of Concept project UniADLP (Grant Agreement No. 101248750). R.W. is funded by the Deutsche Forschungsgemeinschaft (DFG, German Research Foundation) — 535275785. Z.Z. is funded by the Swiss National Science Foundation (SNSF, Grant Agreement No. P500PT_230316).

**Author contributions:** D.A. conceived and supervised the project. Z.Z., M.M., and D.A. conceptualized the ultrasound drivetrain. Z.Z. and M.M. established the experimental setup and methodology and performed the analysis of experimental data. Z.Z., M.M., D.A., and R.W. guided the design of the robotic prototypes. N.G., M.M., Z.Z., and D.A. contributed to the design of the vehicles. M.M., T.O., Z.Z., and D.A. contributed to the design of the submersible. N.G., M.M., and Z.Z. contributed to the fabrication of and experiments with the vehicles. M.M., T.O., and Z.Z. contributed to the fabrication of and experiments with the submersible. A.P., J.S., R.C.-H., and R.W. contributed to theoretical understanding and numerical simulations. A.P. performed the computer simulations of the sound fields generated by the ultrasound transducers. J.S. performed the analytical calculations of the sound fields. A.P. and J.S. prepared the figures and wrote the paragraphs corresponding to their results. Z.Z. and M.M. wrote the original draft of the manuscript. All authors contributed to scientific presentations, discussions, and manuscript editing. R.W. supervised A.P., J.S., and R.C.-H.; D.A. supervised Z.Z., M.M., N.G., and T.O.

**Competing interests:** The authors declare that they have no competing interests.

## Data availability

The data supporting the findings of this study, together with the numerical simulations and the analytical calculations, are available in Zenodo at https://doi.org/10.5281/zenodo.25363729. All other data are present in the paper and the Supplementary Information.

## Code availability

The code used for submersible control, tracking and data analysis is available on GitHub at https://github.com/M-Medany/Ultrasound-driven-Mechanical-Transmission-for-Machines-and-Robots and is archived in Zenodo at https://doi.org/10.5281/zenodo.25363729.